\documentclass{article}
\PassOptionsToPackage{numbers,sort&compress}{natbib}
\usepackage[preprint]{neurips_2026}
\usepackage[T1]{fontenc}
\usepackage{microtype}
\usepackage{amsmath,amssymb,amsfonts}
\usepackage{booktabs,multirow,makecell}
\usepackage{graphicx}
\usepackage{caption}
\usepackage{float}
\usepackage{flafter}            
\usepackage{placeins}           

\usepackage{xcolor}
\usepackage[hidelinks]{hyperref}
\usepackage[capitalize,noabbrev]{cleveref}
\usepackage{algorithm}
\usepackage{algpseudocode}

\newcommand{\Lbar}{\bar{L}}
\newcommand{\Cbar}{\bar{C}}
\newcommand{\Sbar}{\bar{S}}
\newcommand{\wmin}{w_{\min}}

\title{Darwinian Training: History-Dependent Soft Reweighting\\for Learning with Noisy Labels}
\author{Mahmoud Keshavarzi\\
Centre for Neuroscience in Education, Department of Psychology\\
University of Cambridge, Cambridge, CB2 3EB, United Kingdom\\
\texttt{mk919@cam.ac.uk}}
\date{}
\hypersetup{pdftitle={Darwinian Training: History-Dependent Soft Reweighting for Learning with Noisy Labels},pdfauthor={Mahmoud Keshavarzi}}

\begin{document}
\maketitle

\begin{abstract}
Deep neural networks can memorise corrupted training labels, compromising generalisation. Existing methods address label noise through sample selection, robust objectives, multi-network training, or meta-learning with clean validation data. We introduce \emph{Darwinian Training}, a single-network method that estimates each sample's fitness from its training history and continuously adapts that sample's contribution to the loss. All samples remain in training with strictly positive weights, and the method requires neither clean validation data nor an additional network. We compare Darwinian Training with six baselines including standard training, an approximately mean-matched random-weight control, Co-teaching, Generalized Cross Entropy (GCE), Meta-Weight-Net (MW-Net), and tilted empirical risk minimisation (TERM). We evaluate these methods on CIFAR-10, CIFAR-100, and Fashion-MNIST under 20--60\% symmetric label noise, using a common backbone, five random seeds per setting, and paired statistical tests. Darwinian Training achieves the best mean rank among the six single-network methods and the highest final-epoch accuracy among all seven methods at every tested noise level on CIFAR-100. Averaged across the nine dataset--noise settings, its accuracy is 0.31 percentage points below that of the two-network Co-teaching method. Across 45 paired comparisons with single-network baselines, Darwinian Training is significantly better in 35 and significantly worse in one after false-discovery-rate correction. The resulting adaptive weights distinguish clean from corrupted examples, with the mean weight for clean examples being 1.5--10 times that for corrupted examples, whereas the corresponding ratio remains close to one for the random control. Component ablations suggest that historical cross-entropy loss is the strongest contributor to weight separation under the evaluated conditions. The training and ablation code will be released at \url{https://github.com/mk919-sketch/Darwinian-Training} when the repository is made public.
\end{abstract}

\section{Introduction}

Deep neural networks can learn complex patterns but can also memorise arbitrary labels, including incorrect ones \cite{zhang2017understanding}. This presents a challenge when training data contain label errors, as networks may initially learn patterns associated with correctly labelled examples before gradually memorising corrupted labels, potentially impairing generalisation \cite{arpit2017closer,toneva2019empirical}. Such errors are particularly relevant to large datasets collected through crowdsourcing, weak supervision, or automated annotation \cite{song2023learning}. Previous studies have shown that the behaviour of individual examples during training can provide useful information about their reliability. For instance, forgetting events \cite{toneva2019empirical}, the area under the margin \cite{pleiss2020aum}, and measures of prediction confidence and variability \cite{swayamdipta2020cartography} have been investigated as indicators of potentially mislabelled or difficult examples. These findings suggest that tracking how a model learns individual examples over time may provide a more informative basis for assessing their reliability than relying on a single loss observation.

Several approaches seek to limit the influence of erroneous supervision. Loss-correction methods model label corruption and adjust the training objective accordingly \cite{natarajan2013learning,patrini2017making,goldberger2017training}. Robust objectives including Generalized Cross Entropy (GCE) \cite{zhang2018generalized} and symmetric cross entropy \cite{wang2019symmetric} alter how sample losses contribute to optimisation, while early-learning regularisation seeks to limit memorisation of noisy targets \cite{liu2020early}. Although these methods can improve robustness, they do not explicitly maintain a separate history for each training example.

A different set of work uses learning dynamics to select or prioritise training examples. Curriculum and self-paced learning organise examples according to difficulty \cite{bengio2009curriculum,kumar2010selfpaced}, while MentorNet learns a curriculum using a teacher network \cite{jiang2018mentornet}. Co-teaching \cite{han2018coteaching}, Co-teaching+ \cite{yu2019does}, and JoCoR \cite{wei2020combating} use two-network training and selection or agreement mechanisms to reduce the influence of suspected label errors. DivideMix combines sample separation with semi-supervised learning \cite{li2020dividemix}, and Early Cutting uses the model's later training state to filter mislabelled examples that early-stage selection wrongly treats as easy \cite{yuan2025enhancing}. Although selection decisions can be reconsidered across updates, hard selection gives an example either full participation or no participation in a particular update. Such decisions may be sensitive to early, unreliable predictions, and multi-network methods add training complexity.

Adaptive sample weighting provides an alternative to hard sample selection by adjusting the contribution of individual examples to the training objective. Learning-to-Reweight \cite{ren2018learning} and Meta-Weight-Net (MW-Net) \cite{shu2019metaweightnet} use clean validation data to learn sample weights through meta-optimisation. Other approaches adjust sample contributions without relying on clean validation data. Tilted empirical risk minimisation (TERM) \cite{li2021tilted} modifies the aggregation of sample losses, with negative tilting reducing the relative influence of high-loss examples. Stochastic re-weighted gradient descent (RGD) \cite{kumar2024rgd} instead addresses distributional robustness by adapting sample weights to emphasise difficult examples. Although these methods offer different strategies for weighting training examples, they do not explicitly maintain a sample-specific history of learning dynamics. Such a history could provide information about persistent difficulty that is not captured by the current loss alone.

We propose \emph{Darwinian Training}, a single-network method that continuously adjusts each training example's contribution to the loss using its own learning history. Exponential moving averages of cross-entropy loss, observed-label confidence, and changes in loss define a fitness score, which is mapped through a sigmoid to a positive sample weight. This approach retains all training examples while allowing their influence to change over time, requires no clean validation set, and stores only a constant number of values per example. The term \emph{Darwinian} describes this adaptive weighting mechanism rather than genetic operations or competition between samples. In contrast, recent evolution-inspired work by \citet{zheng2026evolution} constructs composite inputs from image groups and uses competition-based scores. Our method neither groups samples nor relies on interactions between them to calculate fitness.

We evaluate the method against six baselines, including Co-teaching, GCE, MW-Net, and TERM, on CIFAR-10, CIFAR-100, and Fashion-MNIST with 20\%, 40\%, and 60\% symmetric label noise, using five random seeds per setting (\cref{sec:results}). Darwinian Training achieves the best mean rank among the evaluated single-network methods and the highest mean accuracy of all seven methods at each noise level on CIFAR-100. Its weights distinguish clean from corrupted examples more strongly than an approximately mean-matched random control (\cref{sec:mechanism}). Component ablations suggest that the loss-history term accounts for most of this separation.

\section{Method}
\label{sec:method}

\subsection{Problem formulation}

We consider $K$-class classification with potentially corrupted labels. The training set is $\mathcal{D}=\{(x_i,\tilde y_i)\}_{i=1}^{N}$, where $N$ is the number of samples, $x_i$ is the input for sample $i$, and $\tilde y_i\in\{1,\ldots,K\}$ is its observed label. The underlying true label $y_i$ may differ from $\tilde y_i$ and is not used for training. A neural network $f_\theta$, parameterised by its trainable weights and biases $\theta$, produces a softmax class probability $p_\theta(c\mid x)$ for class $c\in\{1,\ldots,K\}$. The cross-entropy loss for sample $i$ and input $x$ is $\ell_i(\theta;x)=-\log p_\theta(\tilde y_i\mid x)$. Standard empirical risk minimisation (ERM) minimises the equally weighted objective
\begin{equation}
\mathcal{L}_{\mathrm{ERM}}(\theta)=\frac{1}{N}\sum_{i=1}^{N}\ell_i(\theta;x_i).
\label{eq:erm}
\end{equation}
Darwinian Training instead adapts each sample's contribution to the loss without excluding it from training.

\subsection{Darwinian Training: fitness-based soft reweighting}

Each training sample is assigned a time-varying weight $w_i\in[\wmin,1]$, where $0<\wmin\leq1$ is a fixed lower bound. In the reported protocol, each sample is processed once per epoch $k=1,2,\ldots$, retaining its dataset index and observed label. Its input at epoch $k$, denoted by $x_i^{(k)}$, may differ across epochs because of stochastic data augmentation. For a mini-batch $\mathcal{B}\subseteq\{1,\ldots,N\}$ of $|\mathcal{B}|$ sample indices, the objective is
\begin{equation}
\mathcal{L}_{\mathrm{Darwin}}(\theta;\mathcal{B},k)
=\frac{1}{|\mathcal{B}|}\sum_{i\in\mathcal{B}}w_i\,\ell_i(\theta;x_i^{(k)}).
\label{eq:objective}
\end{equation}
where $w_i$ is the stored weight from the sample's previous epoch, or one before fitness-based weighting begins. The weighted losses are averaged over the mini-batch, without normalisation by the sum of weights. Fitness is estimated from three measurements for each sample. Let $\theta_i^{(k)}$ denote the network parameters at the forward pass in epoch $k$, before the corresponding parameter update. The measurements are
\begin{equation}
\begin{aligned}
L_i^{(k)} &= -\log p_{\theta_i^{(k)}}(\tilde y_i\mid x_i^{(k)}),\\
C_i^{(k)} &= p_{\theta_i^{(k)}}(\tilde y_i\mid x_i^{(k)}),\\
S_i^{(k)} &= \big|L_i^{(k)}-L_i^{(k-1)}\big|,
\end{aligned}
\label{eq:stats}
\end{equation}
where $L_i^{(k)}$ is the observed-label cross-entropy loss, $C_i^{(k)}$ is the probability assigned to that label, and $S_i^{(k)}$ is the absolute change in loss since the preceding epoch. We set $L_i^{(0)}=0$, so $S_i^{(1)}=L_i^{(1)}$ is an initialisation convention rather than an observed change. Subsequent changes in loss may reflect both parameter updates and, where applicable, stochastic augmentation.

To retain information across epochs, each measurement is tracked using a sample-specific exponential moving average (EMA):
\begin{equation}
\begin{aligned}
\Lbar_i^{(k)} &= \lambda\Lbar_i^{(k-1)}+(1-\lambda)L_i^{(k)},\\
\Cbar_i^{(k)} &= \lambda\Cbar_i^{(k-1)}+(1-\lambda)C_i^{(k)},\\
\Sbar_i^{(k)} &= \lambda\Sbar_i^{(k-1)}+(1-\lambda)S_i^{(k)},
\end{aligned}
\label{eq:ema}
\end{equation}
where $\lambda\in[0,1)$ is the EMA decay factor, with larger values retaining earlier observations for longer. The EMAs are initialised as $\Lbar_i^{(0)}=\Cbar_i^{(0)}=\Sbar_i^{(0)}=0$, without bias correction. For a constant measurement, the EMA after $k$ epochs is $(1-\lambda^k)$ times that measurement, and its characteristic memory scale is approximately $1/(1-\lambda)$ epochs. The sample's fitness score combines these historical statistics:
\begin{equation}
F_i^{(k)}=\alpha\Cbar_i^{(k)}-\beta\Lbar_i^{(k)}-\gamma\Sbar_i^{(k)},
\label{eq:fitness}
\end{equation}
where $F_i^{(k)}$ is the fitness computed after sample $i$ is processed in epoch $k$, and $\alpha,\beta,\gamma\geq0$ control the contributions of confidence, loss, and instability, respectively. Higher smoothed confidence increases fitness; higher smoothed loss or instability decreases it. Fitness is not an estimated probability that the observed label is correct. The components are assessed in \cref{sec:ablation}.

\subsection{Weighting function}

Fitness is converted into a provisional weight using the logistic sigmoid $\sigma(z)=1/(1+e^{-z})$:
\begin{equation}
\tilde w_i^{(k)}=\sigma\!\left(sF_i^{(k)}\right),
\label{eq:provisional}
\end{equation}
The weight stored for the next epoch is then bounded by
\begin{equation}
w_i^{(k)}=\operatorname{clip}\!\left(\tilde w_i^{(k)},\wmin,1\right),
\label{eq:weight}
\end{equation}
where $s>0$ controls the sigmoid's sharpness, $\tilde w_i^{(k)}$ is the provisional weight, $w_i^{(k)}$ is the weight stored for the next epoch, and $\operatorname{clip}(z,a,b)=\min\{b,\max\{a,z\}\}$. Weights are not renormalised across samples. With the parameters in \cref{sec:setup}, nonnegative loss and instability imply $F_i^{(k)}\leq\alpha=2$; hence, after warm-up, $w_i^{(k)}\leq\sigma(s\alpha)=\sigma(1)\approx0.7311$. Unit weights are used during warm-up.

\subsection{Training algorithm}

\Cref{alg:darwin} describes the implementation. Here $T$ is the total number of epochs, $T_{\mathrm{warm}}$ is the number of warm-up epochs, and $L_i^{\mathrm{prev}}$ stores the previous loss for sample $i$. Each gradient update uses weights already stored before the forward pass; the resulting loss and confidence values are detached before updating the EMAs and computing weights for the next epoch. With $T_{\mathrm{warm}}=3$, the gradient updates in epochs one through four use unit weights; new weights are computed after gradient steps in epoch four and first affect optimisation in epoch five.

\begin{algorithm}[!htbp]
\caption{Darwinian Training with history-dependent sample weights}
\label{alg:darwin}
\begin{algorithmic}[1]
\Require Dataset $\mathcal D$; network $f_\theta$; epochs $T$; warm-up $T_{\mathrm{warm}}$; parameters $\lambda,\alpha,\beta,\gamma,s,\wmin$
\State Initialise $w_i\gets1$, $\Lbar_i,\Cbar_i,\Sbar_i\gets0$, $L_i^{\mathrm{prev}}\gets0$ for all $i$
\For{$k=1,\ldots,T$}
  \For{each mini-batch $\mathcal B$}
    \State Forward pass: compute $L_i\gets-\log p_\theta(\tilde y_i\mid x_i^{(k)})$ and $C_i\gets p_\theta(\tilde y_i\mid x_i^{(k)})$ for $i\in\mathcal B$
    \State Update $\theta$ with Adam using $|\mathcal B|^{-1}\sum_{i\in\mathcal B}w_iL_i$
    \State For $i\in\mathcal B$: $S_i\gets|L_i-L_i^{\mathrm{prev}}|$; update EMAs using detached measurements (\cref{eq:ema}); $L_i^{\mathrm{prev}}\gets L_i$
    \If{$k>T_{\mathrm{warm}}$}
      \State For $i\in\mathcal B$: $w_i\gets\operatorname{clip}\!\left(\sigma\!\left(s[\alpha\Cbar_i-\beta\Lbar_i-\gamma\Sbar_i]\right),\wmin,1\right)$
    \EndIf
  \EndFor
\EndFor
\end{algorithmic}
\end{algorithm}

The method uses one network, requires no clean validation labels, and stores five additional scalars per sample: a weight, three EMAs, and the previous loss. These updates require no additional network forward or backward passes.

\subsection{Interpretation}

Darwinian Training adjusts the contribution of each training sample through continuous, strictly positive weights rather than excluding samples from optimisation. Because cross-entropy loss and observed-label confidence satisfy $L_i^{(k)}=-\log C_i^{(k)}$, they are not independent measurements. However, their exponential moving averages provide distinct nonlinear summaries of the same prediction history. The instability EMA additionally captures changes in loss across epochs. Unlike negative-tilt TERM, which uses current mini-batch losses, Darwinian Training maintains separate historical statistics for each sample. The comparisons and ablations in this study are consistent with a benefit from loss history but do not isolate it from every other difference between the methods.

\section{Experimental setup}
\label{sec:setup}

We evaluate Darwinian Training on CIFAR-10, CIFAR-100 \cite{krizhevsky2009learning}, and Fashion-MNIST \cite{xiao2017fashion} under symmetric label noise at corruption rates $\eta\in\{0.2,0.4,0.6\}$, using five random seeds (1--5). For each noise rate, a fraction $\eta$ of training samples is selected uniformly at random, and each selected label is replaced by a uniformly sampled incorrect class. The test labels remain unchanged. For each random seed and noise rate, the same label-corruption realisation is used across methods, with the exception that MW-Net subsequently holds out a clean meta-validation subset.

All methods use the same convolutional classifier architecture, comprising five $3\times3$ convolutional layers with 64, 64, 128, 128, and 256 channels, batch normalisation, three max-pooling layers, a fully connected layer with 256 units and dropout of 0.3, and a linear output layer. CIFAR-10 and CIFAR-100 training images undergo random horizontal flipping and random cropping to $32\times32$ pixels after four-pixel padding. Fashion-MNIST images are resized to $32\times32$ pixels without stochastic augmentation. All inputs are normalised using dataset-specific statistics. The classifiers are trained from scratch using Adam with a learning rate of $10^{-3}$, weight decay of $10^{-4}$, and mini-batch size of 128. Training lasts 50 epochs for CIFAR-10 and CIFAR-100 and 15 epochs for Fashion-MNIST. Performance is assessed using final-epoch test accuracy, without selecting checkpoints based on test performance.

For Darwinian Training, the fitness coefficients are fixed at $\alpha=2.0$, $\beta=0.7$, and $\gamma=0.5$, with EMA decay $\lambda=0.9$, sigmoid sharpness $s=0.5$, minimum weight $\wmin=0.03$, and warm-up duration $T_{\mathrm{warm}}=3$ epochs. These parameters remain unchanged across all datasets and noise rates in the main experiments.

We compare Darwinian Training against six baselines: standard empirical risk minimisation (ERM), a random-weight control, Co-teaching \cite{han2018coteaching}, generalised cross entropy (GCE) \cite{zhang2018generalized}, tilted empirical risk minimisation (TERM) \cite{li2021tilted}, and Meta-Weight-Net (MW-Net) \cite{shu2019metaweightnet}. ERM uses unweighted cross-entropy loss, while the random control assigns weights rescaled towards Darwinian Training's final mean weight. Co-teaching trains two networks using a forget rate that increases to the known corruption rate over 10 epochs, with performance averaged across the two networks. GCE uses $q=0.7$, and TERM applies a tilt parameter of $\tau=-0.25$ to mini-batch losses. MW-Net uses 1{,}000 clean samples for meta-optimisation, leaving 49{,}000 CIFAR or 59{,}000 Fashion-MNIST samples for classifier training. Unlike Darwinian Training, Co-teaching requires the specified corruption rate, while MW-Net requires clean validation labels.

For each dataset and noise rate, Darwinian Training is compared with each baseline using final-epoch test accuracies from five matched random seeds. Comparisons are performed using two-sided paired $t$-tests. To account for multiple testing, $p$-values are adjusted using the Benjamini--Hochberg procedure \cite{benjamini1995controlling} across all 54 comparisons (three datasets, three noise rates, and six baselines), with a false discovery rate of 0.05.

\section{Results}
\label{sec:results}

\begin{figure}[!htbp]
\centering
\includegraphics[width=\linewidth]{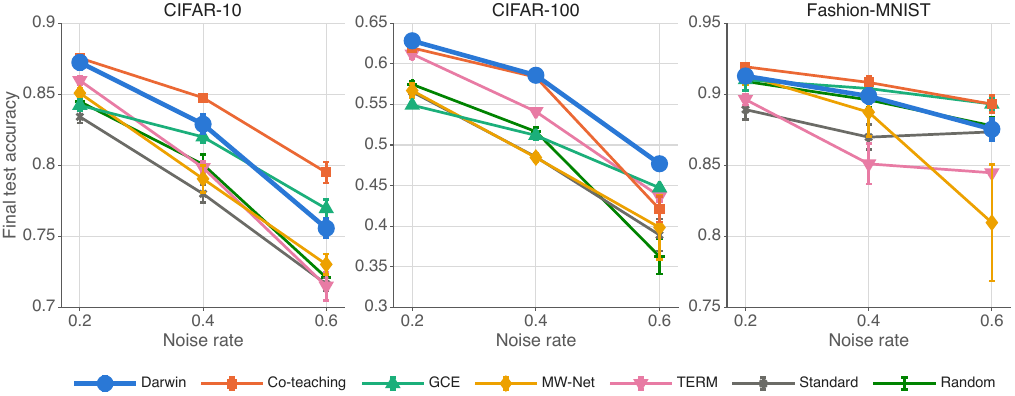}
\caption{Final-epoch test accuracy on CIFAR-10, CIFAR-100, and Fashion-MNIST at 20\%, 40\%, and 60\% symmetric label noise. Points represent mean accuracy across five seeds, with error bars indicating standard deviation.}
\label{fig:final}
\end{figure}

Darwinian Training showed competitive performance across the three datasets, with its strongest results on CIFAR-100. Among the six single-network methods, it achieved the highest mean accuracy in five of the nine dataset--noise conditions and the best mean rank (1.6), followed by GCE (2.8). The final-epoch accuracies are reported in \cref{tab:main} and illustrated in \cref{fig:final}.

\begin{table}[!htbp]
\centering
\caption{Final-epoch test accuracy (\%), reported as mean $\pm$ standard deviation across five random seeds. Bold values indicate the highest accuracy among all seven methods, and underlined values indicate the highest accuracy among single-network methods when different from the overall best. Co-teaching uses two networks, whereas MW-Net additionally requires 1{,}000 clean labelled samples.}
\label{tab:main}
\setlength{\tabcolsep}{3.2pt}
\small
\resizebox{\linewidth}{!}{%
\begin{tabular}{llccccccc}
\toprule
Dataset & $\eta$ & Darwin & Co-teaching & GCE & MW-Net & TERM & Standard & Random \\
\midrule
\multirow{3}{*}{CIFAR-10} & 0.2 & \underline{87.24\,{\scriptsize$\pm$0.43}} & \textbf{87.55\,{\scriptsize$\pm$0.25}} & 84.22\,{\scriptsize$\pm$0.40} & 85.08\,{\scriptsize$\pm$0.32} & 85.96\,{\scriptsize$\pm$0.27} & 83.41\,{\scriptsize$\pm$0.43} & 84.48\,{\scriptsize$\pm$0.38} \\
 & 0.4 & \underline{82.89\,{\scriptsize$\pm$0.63}} & \textbf{84.75\,{\scriptsize$\pm$0.20}} & 82.00\,{\scriptsize$\pm$0.39} & 79.05\,{\scriptsize$\pm$0.96} & 79.83\,{\scriptsize$\pm$0.41} & 78.00\,{\scriptsize$\pm$0.63} & 80.06\,{\scriptsize$\pm$0.72} \\
 & 0.6 & 75.57\,{\scriptsize$\pm$0.60} & \textbf{79.50\,{\scriptsize$\pm$0.74}} & \underline{76.95\,{\scriptsize$\pm$0.65}} & 73.03\,{\scriptsize$\pm$0.73} & 71.50\,{\scriptsize$\pm$1.00} & 71.65\,{\scriptsize$\pm$0.44} & 72.10\,{\scriptsize$\pm$0.80} \\
\midrule
\multirow{3}{*}{CIFAR-100} & 0.2 & \textbf{62.83\,{\scriptsize$\pm$0.34}} & 61.95\,{\scriptsize$\pm$0.16} & 54.90\,{\scriptsize$\pm$0.31} & 56.70\,{\scriptsize$\pm$0.89} & 61.19\,{\scriptsize$\pm$0.52} & 56.54\,{\scriptsize$\pm$0.18} & 57.46\,{\scriptsize$\pm$0.33} \\
 & 0.4 & \textbf{58.58\,{\scriptsize$\pm$0.15}} & 58.35\,{\scriptsize$\pm$0.24} & 51.18\,{\scriptsize$\pm$0.51} & 48.45\,{\scriptsize$\pm$0.46} & 54.11\,{\scriptsize$\pm$0.26} & 48.53\,{\scriptsize$\pm$0.47} & 51.65\,{\scriptsize$\pm$0.51} \\
 & 0.6 & \textbf{47.69\,{\scriptsize$\pm$0.49}} & 42.10\,{\scriptsize$\pm$1.59} & 44.73\,{\scriptsize$\pm$0.33} & 39.85\,{\scriptsize$\pm$3.95} & 43.69\,{\scriptsize$\pm$0.64} & 38.93\,{\scriptsize$\pm$1.96} & 36.28\,{\scriptsize$\pm$2.17} \\
\midrule
\multirow{3}{*}{Fashion-MNIST} & 0.2 & 91.28\,{\scriptsize$\pm$0.18} & \textbf{91.93\,{\scriptsize$\pm$0.24}} & 91.02\,{\scriptsize$\pm$0.76} & \underline{91.33\,{\scriptsize$\pm$0.65}} & 89.63\,{\scriptsize$\pm$0.39} & 88.92\,{\scriptsize$\pm$0.71} & 90.90\,{\scriptsize$\pm$0.22} \\
 & 0.4 & 89.87\,{\scriptsize$\pm$0.49} & \textbf{90.83\,{\scriptsize$\pm$0.39}} & \underline{90.40\,{\scriptsize$\pm$0.56}} & 88.74\,{\scriptsize$\pm$1.74} & 85.10\,{\scriptsize$\pm$1.42} & 86.98\,{\scriptsize$\pm$0.88} & 89.60\,{\scriptsize$\pm$0.53} \\
 & 0.6 & 87.54\,{\scriptsize$\pm$0.71} & 89.30\,{\scriptsize$\pm$0.60} & \textbf{89.31\,{\scriptsize$\pm$0.45}} & 80.97\,{\scriptsize$\pm$4.10} & 84.47\,{\scriptsize$\pm$0.20} & 87.35\,{\scriptsize$\pm$0.48} & 87.78\,{\scriptsize$\pm$0.61} \\
\bottomrule
\end{tabular}%
}
\end{table}

\begin{figure}[!htbp]
\centering
\includegraphics[width=\linewidth]{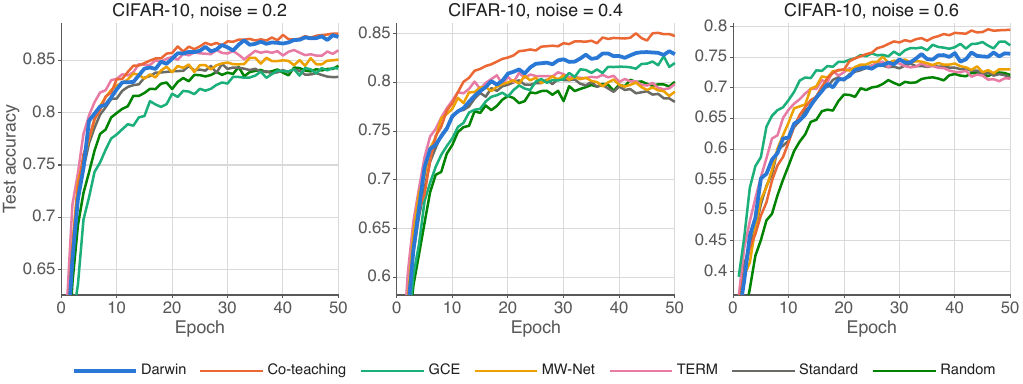}
\caption{Evolution of mean test accuracy across training epochs on CIFAR-10 at 20\%, 40\%, and 60\% symmetric label noise (left to right). Curves represent averages across five seeds. Co-teaching achieves the highest final accuracy at all three noise rates.}
\label{fig:dyn_c10}
\vspace{2em}
\includegraphics[width=\linewidth]{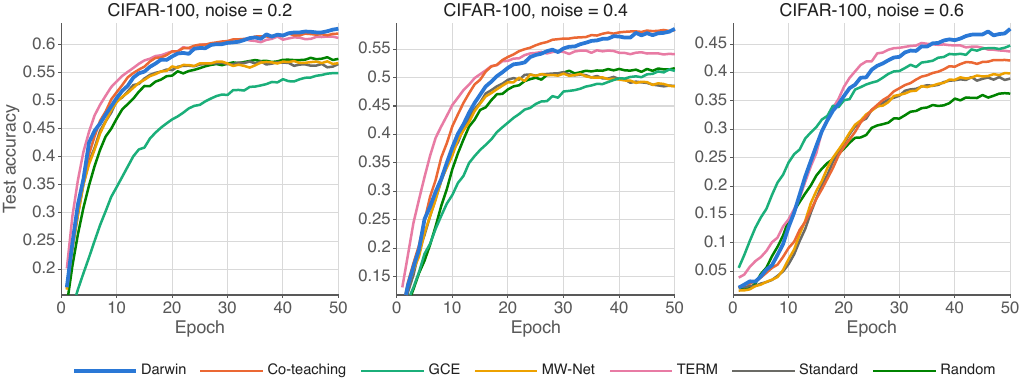}
\caption{Evolution of mean test accuracy across training epochs on CIFAR-100 at 20\%, 40\%, and 60\% symmetric label noise. Darwinian Training achieves the highest final accuracy at each noise rate, with particularly strong later-epoch performance at 60\% noise.}
\label{fig:dyn_c100}
\vspace{2em}
\includegraphics[width=\linewidth]{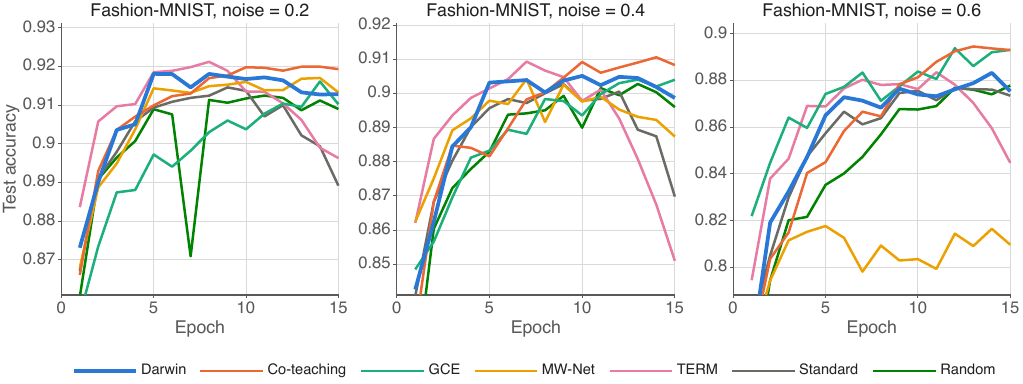}
\caption{Evolution of mean test accuracy across the 15 training epochs on Fashion-MNIST at 20\%, 40\%, and 60\% symmetric label noise. Co-teaching and GCE generally achieve higher final accuracy than Darwinian Training, particularly at higher noise rates.}
\label{fig:dyn_fm}
\end{figure}

On CIFAR-100, Darwinian Training achieved the highest accuracy among all seven methods at each noise rate, including the two-network Co-teaching method. Averaged across the three noise rates, its accuracy was 56.4\%, compared with 54.1\% for Co-teaching, 53.0\% for TERM, and 50.3\% for GCE. At 60\% noise, Darwinian Training reached 47.69\%, exceeding the next-best method, GCE, by 2.96 percentage points and Co-teaching by 5.59 points. On CIFAR-10, Co-teaching achieved the highest accuracy at all three noise rates, while Darwinian Training outperformed standard training, the random-weight control, TERM, and MW-Net throughout. On Fashion-MNIST, Co-teaching and GCE generally performed better, and Darwinian Training showed no statistically significant advantage over the random-weight control. Across all nine conditions, the unweighted mean accuracy was 75.94\% for Darwinian Training and 76.25\% for Co-teaching, a difference of 0.31 percentage points, despite Darwinian Training using only one network. The evolution of test accuracy across training epochs is shown in \cref{fig:dyn_c10,fig:dyn_c100,fig:dyn_fm}.

Paired statistical comparisons further supported these findings. Following Benjamini--Hochberg correction across 54 comparisons, Darwinian Training significantly outperformed single-network baselines in 35 of 45 comparisons and performed significantly worse in only one (GCE on Fashion-MNIST at 60\% noise). It outperformed TERM significantly in all nine conditions and MW-Net in seven, while the difference from MW-Net on Fashion-MNIST at 20\% noise was not significant. 

\section{Analysis of sample weights}
\label{sec:mechanism}

\begin{figure}[!t]
\centering
\includegraphics[width=\linewidth]{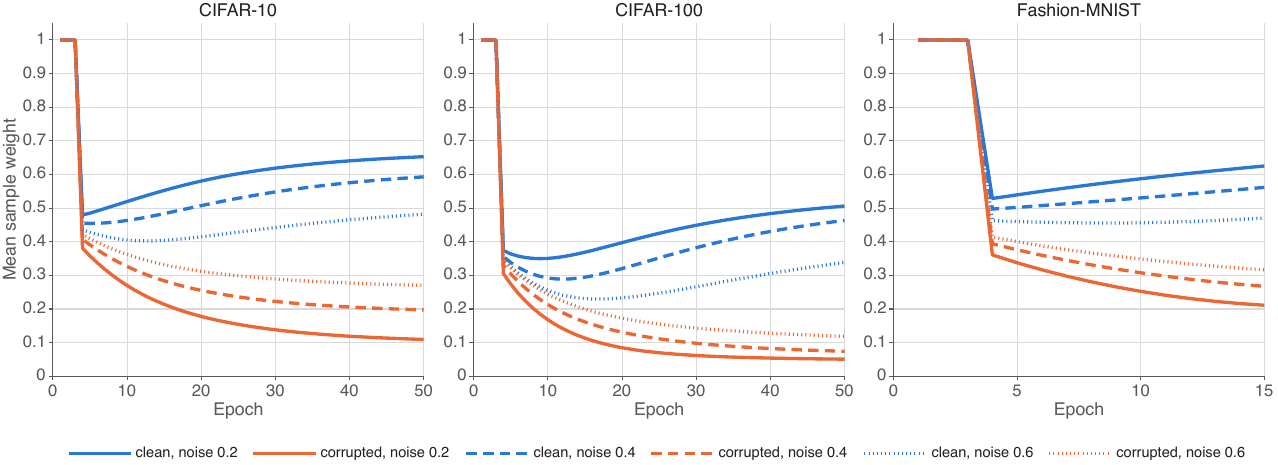}
\caption{Evolution of mean sample weights for clean and corrupted training samples on CIFAR-10, CIFAR-100, and Fashion-MNIST at 20\%, 40\%, and 60\% symmetric label noise, averaged over five seeds. Weights are first updated during epoch four and applied to gradient updates from epoch five.}
\label{fig:weights}
\end{figure}

The known corruption status of each training sample allows us to examine how Darwinian Training distributes weights between clean and corrupted samples. The final mean weights and their ratios are reported in \cref{tab:weights}, while their evolution during training is shown in \cref{fig:weights}.

\begin{table}[!htbp]
\centering
\caption{Final mean weights assigned to clean and corrupted samples and their ratio (clean/corrupted), averaged over five seeds. The random control assigns weights independently of label correctness, with its overall weight scale approximately matched to Darwinian Training.}
\label{tab:weights}
\setlength{\tabcolsep}{4pt}
\small
\begin{tabular}{llccc}
\toprule
Method & Dataset & $\eta=0.2$ & $\eta=0.4$ & $\eta=0.6$ \\
\midrule
Darwin & CIFAR-10 & 0.653 / 0.109 / 5.97 & 0.593 / 0.197 / 3.00 & 0.482 / 0.270 / 1.78 \\
Darwin & CIFAR-100 & 0.506 / 0.051 / 9.96 & 0.463 / 0.074 / 6.23 & 0.339 / 0.119 / 2.85 \\
Darwin & Fashion-MNIST & 0.625 / 0.211 / 2.96 & 0.562 / 0.267 / 2.10 & 0.470 / 0.316 / 1.49 \\
\midrule
Random & CIFAR-10 & 0.543 / 0.541 / 1.00 & 0.435 / 0.434 / 1.00 & 0.356 / 0.354 / 1.00 \\
Random & CIFAR-100 & 0.415 / 0.414 / 1.00 & 0.308 / 0.307 / 1.00 & 0.207 / 0.207 / 1.00 \\
Random & Fashion-MNIST & 0.541 / 0.542 / 1.00 & 0.444 / 0.443 / 1.00 & 0.378 / 0.378 / 1.00 \\
\bottomrule
\end{tabular}
\end{table}

Darwinian Training consistently assigns higher mean weights to clean than to corrupted samples, with clean-to-corrupted ratios ranging from 1.5 to 10 across the evaluated conditions. The strongest separation occurs on CIFAR-100, with ratios of 10.0 and 6.2 at 20\% and 40\% noise, respectively. In contrast, the random-weight control produces ratios close to one (0.999--1.004). Together with the accuracy differences reported in \cref{tab:main}, these findings suggest that the sample-dependent allocation of weights contributes to performance beyond their average magnitude, although the control does not isolate this effect from differences in optimisation trajectories.

The weight trajectories in \cref{fig:weights} show that clean and corrupted samples begin to receive different mean weights after warm-up. Corrupted-sample weights generally decrease during training, whereas clean-sample weights remain comparatively higher. The separation generally decreases at higher noise rates and is less pronounced on Fashion-MNIST.

\section{Ablation analysis}
\label{sec:ablation}

To assess the contribution of each fitness component, we evaluated seven variants of Darwinian Training on CIFAR-100 at 40\% and 60\% symmetric label noise, using three random seeds. These included the full method, three variants with one component removed, and three variants retaining only one component. Component-removal variants used the original coefficients, whereas single-component variants used a unit coefficient for the retained term. All other training settings remained unchanged. \Cref{tab:ablation} reports final-epoch test accuracy.

\begin{table}[!htbp]
\centering
\caption{Component ablation on CIFAR-100: final-epoch test accuracy (\%), reported as mean $\pm$ standard deviation across three seeds. Bold values indicate the highest accuracy at each noise rate.}
\label{tab:ablation}
\setlength{\tabcolsep}{3pt}
\small
\resizebox{\linewidth}{!}{%
\begin{tabular}{lccccccc}
\toprule
$\eta$ & Full & No conf. & No loss & No instab. & Conf.\ only & Loss only & Instab.\ only \\
\midrule
0.4 & \textbf{58.60 $\pm$ 0.10} & 57.62 $\pm$ 0.33 & 51.60 $\pm$ 1.00 & 57.75 $\pm$ 0.08 & 50.58 $\pm$ 0.29 & 58.41 $\pm$ 0.13 & 50.70 $\pm$ 0.42 \\
0.6 & 47.72 $\pm$ 0.49 & 46.71 $\pm$ 1.20 & 40.66 $\pm$ 1.92 & 46.53 $\pm$ 2.04 & 40.99 $\pm$ 0.87 & \textbf{49.10 $\pm$ 0.94} & 39.76 $\pm$ 2.16 \\
\bottomrule
\end{tabular}%
}
\end{table}

The loss-history component made the strongest contribution to performance and weight separation. Variants retaining this component achieved higher accuracy and greater separation between clean and corrupted samples (weight ratios of 2.2--7.1), whereas variants without it showed lower accuracy and ratios closer to one (0.97--1.23). Confidence and instability alone provided limited discrimination under the evaluated conditions. However, removing or retaining individual terms also changes the scale of the fitness scores and resulting weights, so these differences cannot be attributed exclusively to the information represented by each component.

The loss-only variant achieved 58.41\% accuracy at 40\% noise, close to the full method (58.60\%), and 49.10\% at 60\% noise, exceeding the full method (47.72\%) and all baselines in \cref{tab:main}. At 60\% noise, it also showed greater clean-to-corrupted weight separation than the full method (4.20 versus 2.84). However, these exploratory findings are limited to one dataset, two noise rates, and three seeds. The main experiments therefore retain the original three-component fitness function.

\FloatBarrier
\section{Discussion and conclusion}
\label{sec:discussion}
\label{sec:conclusion}

Darwinian Training uses sample-specific learning histories to adjust contributions to optimisation through continuous, nonzero weights, without requiring clean validation labels or a second network. Its strongest performance was observed on CIFAR-100, where it achieved the highest final-epoch accuracy among all seven methods at each noise rate. Across the nine dataset--noise conditions, its mean accuracy was 75.94\%, compared with 76.25\% for the two-network Co-teaching method. However, Co-teaching performed better on CIFAR-10 and generally on Fashion-MNIST. These findings demonstrate the competitiveness of history-dependent reweighting, rather than its consistent superiority across datasets.

The analysis of sample weights provides insight into this performance. Darwinian Training assigned clean samples approximately 1.5--10 times the mean weight of corrupted samples, whereas the approximately mean-matched random control produced ratios close to one. This suggests that sample-dependent weight allocation is important, although differences in the temporal evolution of weights and optimisation trajectories prevent a definitive causal attribution.

Component ablations indicated that historical cross-entropy loss made the strongest contribution to performance and clean--corrupted weight separation under the tested conditions. Confidence and loss are mathematically related, although their exponential moving averages provide different summaries of prediction history. The instability component showed limited discrimination when used alone. At 60\% noise on CIFAR-100, the loss-only variant achieved 49.10\% accuracy, compared with 47.72\% for the full method. However, these exploratory ablations involved only three seeds and did not control for differences in fitness-score and weight scales. Similarly, the comparison with TERM is consistent with a potential benefit from historical loss information but does not isolate this factor from other methodological differences.

Several limitations warrant consideration. The evaluation was restricted to synthetic symmetric label noise, three image-classification datasets, and a single convolutional architecture. Performance under asymmetric or instance-dependent noise remains unknown, particularly when difficult but correctly labelled samples exhibit training histories similar to those of corrupted samples. The fitness coefficients and weighting parameters were fixed in the main experiments, and their broader sensitivity was not systematically assessed. Future work should examine larger architectures and real-world noisy-label datasets, assess the treatment of informative difficult samples, and directly compare current-loss and history-dependent weighting under matched conditions.

Overall, the findings support sample-specific learning history as a promising basis for soft reweighting under symmetric label noise. Darwinian Training achieves competitive accuracy without clean validation labels or an additional network, while the ablation results identify historical loss as a particularly informative component warranting further investigation.

\bibliographystyle{unsrtnat}
\bibliography{references}

\end{document}